\documentclass[]{style}
\usepackage{eso-pic}
\usepackage{lmodern,needspace}

\titleformat*{\paragraph}{\bfseries}

\renewcommand{\authorfont}{\fontsize{11}{12.5}\selectfont}
\newcommand{\webpage}[1]{\contribution{#1}}
\usepackage{enumitem}
\usepackage[toc,page,header]{appendix}

\usepackage[utf8]{inputenc} 
\usepackage[T1]{fontenc} 
\usepackage{hyperref} 
\usepackage{url}
\usepackage{array} 
\usepackage{booktabs}
\usepackage{amsfonts} 
\usepackage{nicefrac}
\usepackage{microtype} 
\usepackage{xcolor} 
\usepackage{xspace}
\usepackage{bm}
\usepackage{bbm}
\usepackage{bbding}
\usepackage{tabularx}
\usepackage{textcomp}
\usepackage{amssymb}
\usepackage{enumitem}
\usepackage{amsmath}
\usepackage{mathtools}
\usepackage{amsthm}
\usepackage{multirow}
\usepackage{makecell}
\usepackage{color}
\usepackage{colortbl}
\usepackage{adjustbox}
\usepackage{caption}
\usepackage{graphicx}
\usepackage{wrapfig}
\usepackage{array}
\usepackage{multicol}
\usepackage{lipsum}

\usepackage{marvosym}
\usepackage{textcomp}
\usepackage{fontawesome}

\definecolor{myyellow}{RGB}{255,192,0}
\definecolor{mygreen}{RGB}{107,170,64}

\definecolor{mywrite}{RGB}{255,227,132}

\title{Emerge-ICL: A Unified Interaction \\ Context for Robot Use Agent System}

\author{{\bfseries 
Ziyang Chen$^{*,1}$, 
Longfei Li$^{*}$, 
Fan Du$^{*,2}$, 
Qingchi Yu$^{1}$, \\ 
Xinrun Xu$^{1}$, 
Bin Qian$^{1}$, 
Lu Enqiao$^{3}$, 
Du Qiang$^{1}$, \\
Zhirui Fang$^{4,\dagger}$, 
Shuyan Li$^{1}$, 
Weijian Deng$^{1}$, 
Xiu Li$^{1,}$\textsuperscript{\Letter}
}}

\affiliation{{\small
$^{1}$Tsinghua University \\
$^{2}$Southern University of Science and Technology \quad
$^{3}$The Chinese University of Hong Kong, Shenzhen \\[0.15em]
$^{4}$Nanyang Technological University

\vspace{\baselineskip}
{
$^{*}$Equal contribution
\hspace{0.9em}
$^{\dagger}$ Project leader
\hspace{0.9em}
\textsuperscript{\Letter}Corresponding author
}\\[0.55em]

}}

\webpage{\centering
{\color{blue!70!black}\faLink}\,
\href{https://emerge-policy.github.io/EMERGE-ICL/}{\textbf{Website}}
\hspace{6em}
{\color{black}\faGithub}\,
\href{https://github.com/EMERGE-Policy/EMERGE-ICL}{\textbf{Code}}
}

\usepackage{pdflscape,longtable}
\tcbuselibrary{listings}

\newtcblisting{recordbox}[1]{%
    listing only,
    title={#1},
    colback=gray!7,
    colbacktitle=gray!7,
    colframe=blue!65,
    coltitle=black,
    fonttitle=\bfseries,
    boxrule=0.5pt,
    arc=2mm,
    listing options={
        basicstyle=\ttfamily\scriptsize,
        breaklines=true,
        columns=fullflexible,
        keepspaces=true,
        showstringspaces=false
    }
}

\newcommand{\wj}[1]{{\color{black}#1}}
\newcommand{\jsoncell}[1]{\begin{minipage}[t]{\linewidth}\raggedright\ttfamily\tiny #1\end{minipage}}

\firstfig[width=\linewidth][\textwidth]{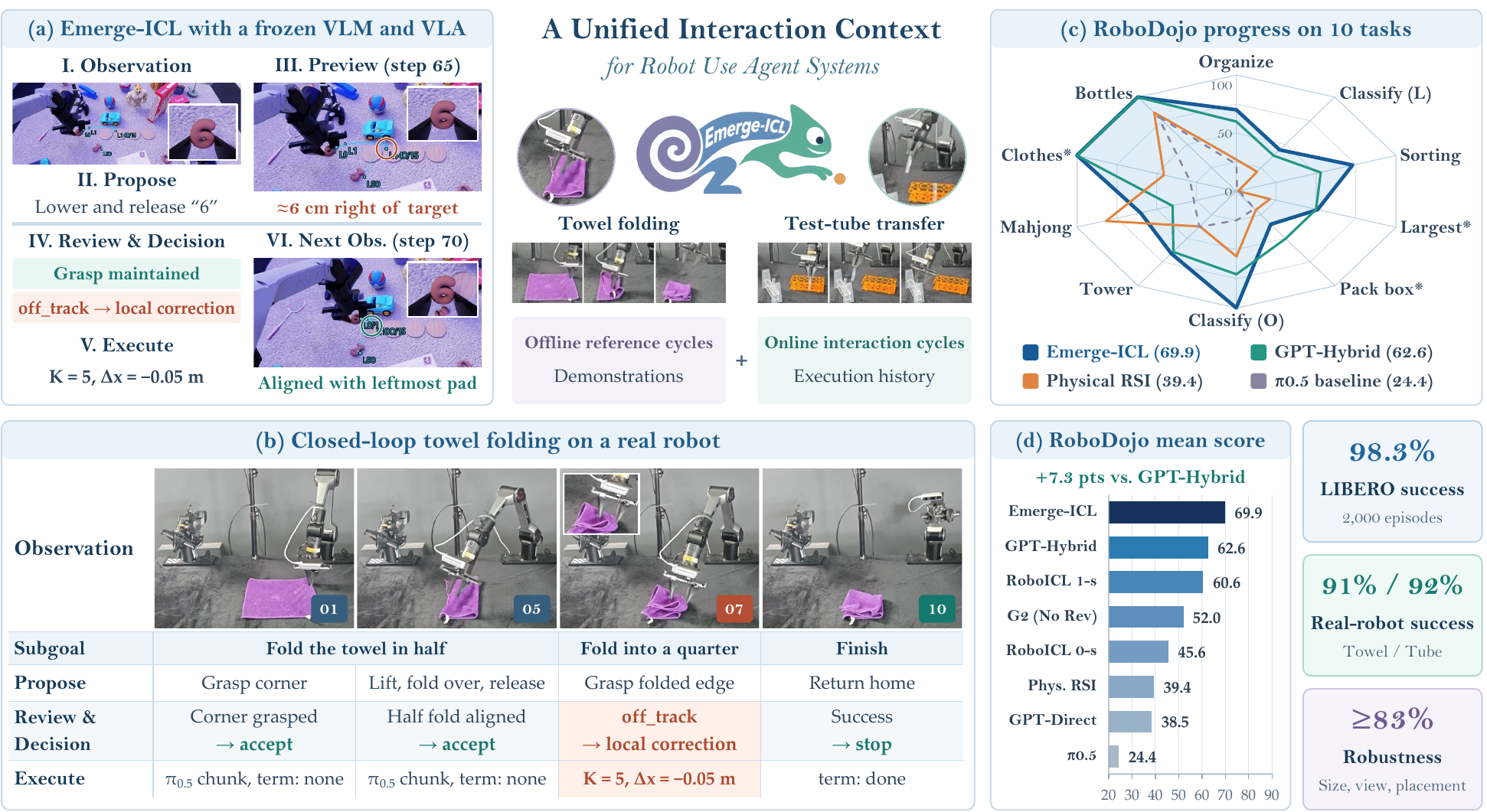}
{{\textbf{Overview and evaluation of Emerge-ICL.}} (a) A frozen multimodal agent reviews candidate actions from a frozen VLA using interaction history and geometric previews, then selects an execution horizon or local correction. (b) Closed-loop towel folding on a real robot illustrates execution review and recovery. (c,d) RoboDojo results show task-level progress across 10 tasks and mean progress; side callouts summarize LIBERO and real-robot performance.}
{fig:001}

\abstract{
\wj{A pretrained vision-language-action (VLA) policy may propose transporting an object even when the preceding grasp fails. A robot-use agent therefore needs to check what happened before deciding how to execute the next action. We introduce \textbf{\method}, a framework that uses reference examples and the robot's execution history to guide these decisions. Its unified interaction context records what the robot observes, what action is proposed, what is executed, and what happens afterward. Reference examples show how actions unfold across a task, while online history provides evidence of progress and failures in the current episode. Before execution, the system draws the proposed robot path on the current image. A multimodal agent uses this preview and interaction records to assess the preceding outcome and proposed motion. It then chooses how much of the proposed sequence to execute, makes a local correction, or directly commands a geometric movement. Execution feedback and new observations update the context for later decisions. Both the agent and VLA policy remain frozen; adaptation occurs through context. On ten RoboDojo tasks, \method achieves a mean progress score of 69.90, compared with 62.60 for GPT-as-Policy Hybrid, and reaches 98.3\% success over 2,000 LIBERO episodes.}
}

\definecolor{BlockC}{gray}{0.98}  
\definecolor{BlockA}{RGB}{191,211,230}
\definecolor{BlockB}{RGB}{199,233,192} 
\definecolor{myred}{RGB}{200,66,25}

\definecolor{hybridfill}{HTML}{F4EFF8}
\definecolor{zeroshotfill}{HTML}{EAF3FC}
\definecolor{oneshotfill}{HTML}{FFF2E2}

\newcommand{\method}{\textsc{RUA-ICL}\xspace}

\begin{document}
\AddToShipoutPictureFG*{%
  \AtPageUpperLeft{%
    \setlength{\unitlength}{1pt}%
    \put(68,-84){\includegraphics[height=8.4mm]{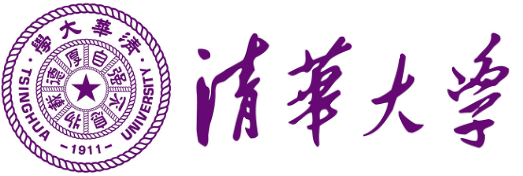}}%
    \put(542,-87){\makebox[0pt][r]{\includegraphics[height=10.4mm]{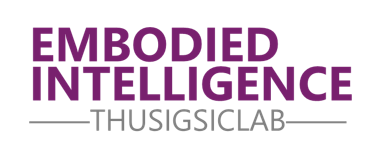}}}%
  }%
}

\maketitle

\section{Introduction}
\label{sec:introduction}

\wj{Pretrained VLA models provide increasingly capable visuomotor policies for robotic manipulation~\cite{openvla2024,black2024pi0,black2025pi05}. General-purpose vision-language models offer complementary abilities in instruction understanding, visual reasoning, and tool use~\cite{galbot2026astra,chu2026openrua,cheng2026gptpolicy}. Bringing these capabilities together, robot-use agents (RUAs) and harness-based systems use high-level reasoning to coordinate pretrained policies and control tools~\cite{fang2026emerge,huang2026roboharness}. The agent must decide how to use a policy as execution unfolds, including when to continue its proposed motion and when to intervene.}

\wj{Interaction experience provides a natural basis for these decisions. In-context learning (ICL) allows a model to condition its behavior on examples and feedback at inference time without parameter updates~\cite{brown2020language}. In robotics, demonstration-conditioned policies and retrieval-based methods use contextual examples to adapt behavior~\cite{fu2024context,vosylius2025instant,sridhar2025ricl}. Recent agent-based approaches extend this direction: GPT-Policy and RoboICL organize demonstrations and online histories for robot control~\cite{cheng2026gptpolicy,liu2026roboicl}, Zeva retains evidence from physical interactions~\cite{chen2026zeva}, and world in-context learning builds task memory through simulation rehearsal~\cite{fang2026wicl}. Together, these studies motivate using deployment-time context to improve how existing capabilities are applied. For agents supervising pretrained policies, a key question is how that experience should inform the execution of a specific action proposal.}

\wj{Consider a robot instructed to pick up a bottle and place it in a box. A grasp attempt may leave the bottle on the table, while the next policy proposal moves the gripper toward the box. The agent needs evidence that the grasp failed and an understanding of the proposed motion to recognize why execution should change. An action command alone cannot provide this evidence: closing the gripper does not establish that an object is held, and a partially executed sequence may leave a different state from the one its full execution would produce. Moreover, an object may slip only after transport begins. Experience is therefore useful for action review when it preserves the connection between what was proposed, what ran, and what was observed.}

\wj{These observations lead to our central question: \emph{how can a robot-use agent use interaction context to decide when to continue, shorten, or correct a pretrained policy's proposed motion?} We approach this question through two connected design requirements. The context should preserve execution evidence in a form that can inform subsequent decisions, and the current proposal should be presented in a form the agent can inspect alongside that evidence.}

\wj{We introduce \textbf{\method}, a framework that enables a robot-use agent to review proposed actions in light of its interaction experience. The agent combines evidence of previous execution with a geometric preview of the next candidate, connecting what has happened to what the robot is about to do. The preview overlays the commanded robot path and gripper events on the current image, making the proposal accessible to visual reasoning without simulating object dynamics. Within a propose--preview--review--execute loop, the agent uses this evidence to select an execution prefix, apply a bounded local correction, or temporarily invoke geometric control (Figure~\ref{fig:001}(a)).}

\wj{For this review to benefit from experience, the agent needs to retain how earlier decisions relate to their physical consequences. We therefore organize reference examples and online interactions into a unified context that links observations, proposals, execution decisions, and subsequent feedback (Figure~\ref{fig:001}(b)). Controller-generated receipts record what actually ran, while later observations provide evidence of outcomes, including delayed effects and failures. Selected records form a bounded multimodal working context, allowing each new review to draw on both prior examples and the robot's own execution history. Both the agent and VLA remain frozen: the VLA supplies actions from current observations and the original instruction, while context guides the agent's execution decisions.}

\wj{We instantiate the framework on RoboDojo~\cite{chen2026robodojo} and LIBERO~\cite{liu2023libero} through embodiment-specific adapters. On ten RoboDojo tasks, \method achieves a mean progress score of 69.90, compared with 62.60 for GPT-as-Policy Hybrid. On LIBERO, it reaches 98.3\% success over 2,000 episodes, with its largest per-suite improvement over the listed VLA baseline on long-horizon tasks. These results evaluate the same context and review design across different robot embodiments and execution interfaces.}

\wj{Our contributions are threefold:}
\begin{itemize}[leftmargin=*]
\item \wj{We introduce a unified interaction context that connects proposed actions, execution decisions, controller feedback, and observed outcomes, supporting action review with reference examples and online experience.}
\item \wj{We develop a propose--preview--review--execute loop that combines geometric motion previews with execution evidence to guide execution horizons and local corrections with the multimodal agent and VLA policy frozen.}
\item \wj{We instantiate and evaluate the framework on RoboDojo and LIBERO, with a case study illustrating how review, correction, and verification support resumed execution.}
\end{itemize}

\section{Related Work}
\label{sec:Related Work}

\paragraph{Robot-use agents and robot harnesses.}
Robot-use agents connect high-level language reasoning to physical execution through grounded skills, executable programs, and flexible action interfaces. Early approaches such as SayCan and Code as Policies establish this connection through skill selection and program generation~\cite{ahn2022saycan,liang2023code}, while subsequent work explores action abstraction, perceptual grounding, and tool interfaces for robot interaction~\cite{fu2026capx,chu2026openrua,chen2026showharness}. Pretrained VLAs provide reusable visuomotor capabilities~\cite{openvla2024,black2025pi05}, works of postraining~\cite{huang2025co,intelligence2025pi} further enhance the model’s capabilities, while recent robot harnesses extend their deployment through policy orchestration, memory management, and execution feedback~\cite{zhang2026harnessvla,huang2026roboharness,fang2026emerge,lu2026logiv,liu2026phyagentos}. Recent approaches also investigate action verification and execution-time intervention, enabling agents to monitor policy execution and make corrective adjustments when necessary~\cite{wang2026svvla,galbot2026astra}. Building on these efforts, \method{} focuses on organizing action proposals, execution decisions, and controller feedback into a unified interaction context that preserves their semantic and temporal relationships across decisions.

\paragraph{Embodied in-context learning and interaction context.}
Embodied in-context learning enables robot policies to adapt at deployment by conditioning on demonstrations, structured observation-action representations, or retrieved experience~\cite{fu2024context,vosylius2025instant,sridhar2025ricl,yang2026icivla}. At the agent level, approaches reuse interaction experience through verbal reflections, explicit state representations, and assessments of previous robot attempts~\cite{shinn2023reflexion,yoneda2024statler,shah2025liten}. Recent work further explores how demonstrations and online interactions can be organized into structured, reusable contexts. GPT-Policy and RoboICL incorporate reference demonstrations and interaction histories into their context representations, including information about action execution and feedback~\cite{cheng2026gptpolicy,liu2026roboicl}. Other approaches investigate complementary forms of experience reuse through causal interaction modeling and simulation-based rehearsal, incorporating observed state changes and environmental feedback into memory~\cite{chen2026zeva,fang2026wicl}. Building on these approaches, \method{} connects action proposals, pre-execution reviews, execution decisions, and subsequent observations within a unified interaction context, preserving the semantic and temporal relationships among different stages of interaction.
\section{\method}
\label{sec:method}

\begin{figure*}[t]
  \centering
  \includegraphics[width=\textwidth]{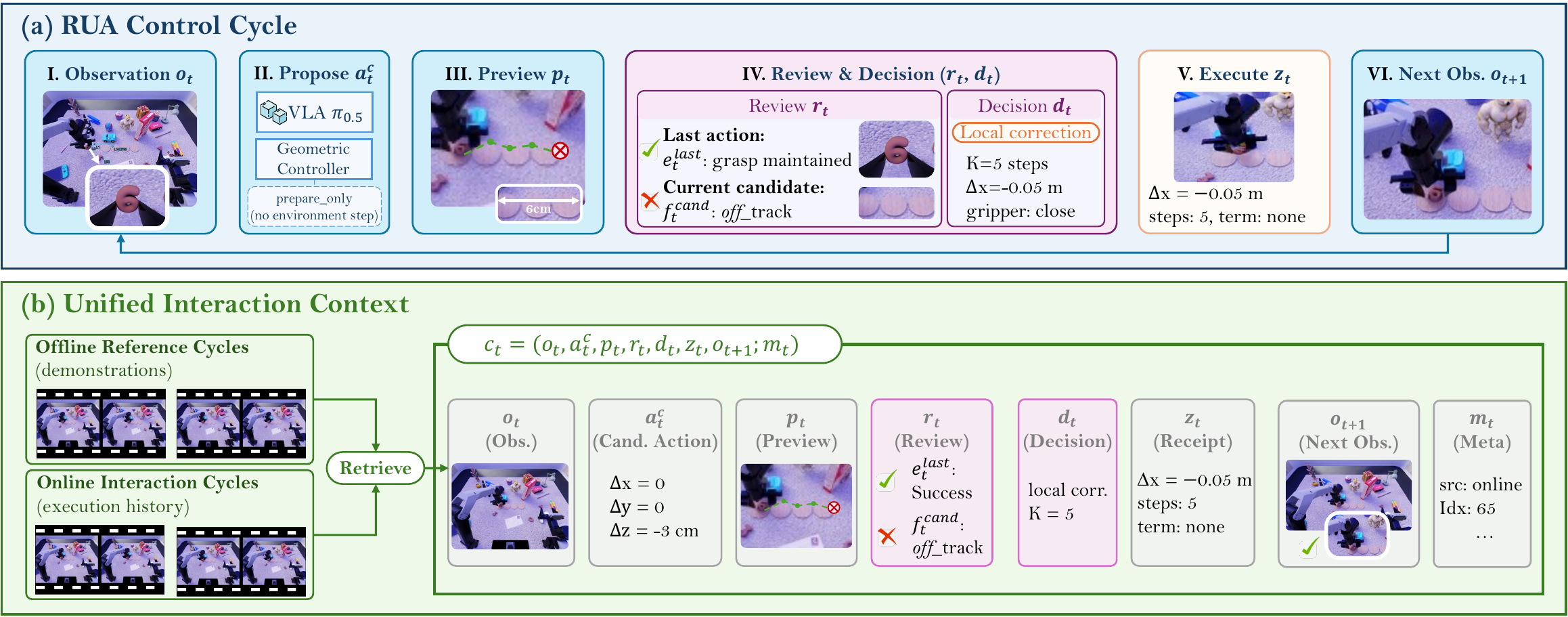}

  \caption{\textbf{Overview of the proposed framework.}
  (a) The agent reviews a candidate action using its geometric preview
  and evidence from preceding execution before selecting commands
  for the controller. Execution feedback and the next observation
  close the control cycle.
  (b) Offline references and online interactions share a cycle-level
  representation for retrieval, preserving the links among observations,
  proposals, previews, reviews, decisions, and execution receipts,
  together with source and temporal metadata.}

  \label{fig:method}
\end{figure*}

\wj{\method uses interaction experience to guide the execution of a pretrained robot policy. As shown in Figure~\ref{fig:method}(a), the agent reviews a proposed motion before selecting how to execute it; the resulting feedback informs later decisions. Figure~\ref{fig:method}(b) shows how reference examples and online interactions are organized into a common context for this review. We first introduce the control cycle, then describe its records, context construction, and execution decisions.}

\subsection{RUA Control Cycle}
\label{sec:control_cycle}

\wj{The system combines a frozen multimodal agent, a frozen VLA policy, and geometric control tools. The VLA supplies candidate manipulation actions, while the agent uses the current scene and interaction context to decide how control should proceed. At round $t$, the agent receives
\begin{equation*}
    o_t = (I_t, s_t, n_t, \sigma_t),
\end{equation*}
where $I_t$ denotes the available RGB observations, $s_t$ the robot state, $n_t$ the native control-step count, and $\sigma_t$ the environment's termination or success status. Decision rounds index agent decisions, rather than individual low-level control steps. $s_t$ includes arm, end-effector, and gripper states.}

\wj{Given the task instruction $g$, the agent requests a candidate $a_t^c$ from the VLA policy or a geometric control tool. Candidate preparation uses a \texttt{prepare\_only} operation that returns action parameters without advancing the environment. The prepared candidate is retained for review and initial execution, so the agent inspects the same proposal on which its decision is based. The resulting cycle is
\begin{equation}
    o_t \rightarrow a_t^c \rightarrow p_t \rightarrow (r_t,d_t)
    \rightarrow z_t \rightarrow o_{t+1},
    \label{eq:control_cycle}
\end{equation}
where $p_t$ is the geometric preview, $r_t$ the agent's review, $d_t$ its execution decision, and $z_t$ the controller-generated execution receipt. In Eq.~\eqref{eq:control_cycle}, the next observation closes the cycle and informs the next review.}

\subsection{Unified Interaction Context}
\label{sec:interaction_context}

\wj{To reuse a cycle, the context must preserve the relationship between the proposed action, the execution decision, and the observed result. We organize reference examples and online interactions using the common schema
\begin{equation}
    c_t = \left(o_t, a_t^c, p_t, r_t, d_t, z_t, o_{t+1}; m_t\right),
    \label{eq:cycle_record}
\end{equation}
where $m_t$ identifies the record's source and its temporal position and associations within a trajectory. Figure~\ref{fig:method}(b) illustrates this representation. Reference records provide examples of task execution, while online records preserve evidence from the current rollout. Source information distinguishes their roles within the context.}

\wj{The fields in Eq.~\eqref{eq:cycle_record} distinguish three stages of an interaction: $a_t^c$ specifies the proposal, $d_t$ specifies the agent's chosen execution, and $z_t$ reports what the controller actually ran. The receipt contains the executed commands, number of steps, and termination reason, including partial execution or interruption. Physical outcomes are assessed from subsequent observations; executing a gripper-close command, for example, does not by itself establish a successful grasp.}

\wj{The review contains two assessments:
\begin{equation*}
    r_t = \left(\ell_t^{\mathrm{last}}, e_t^{\mathrm{last}},
    f_t^{\mathrm{cand}}, e_t^{\mathrm{cand}}\right).
\end{equation*}
Here, $\ell_t^{\mathrm{last}}$ is the agent's assessment of the preceding execution chunk, supported by visual evidence $e_t^{\mathrm{last}}$. The assessment $f_t^{\mathrm{cand}}$ describes whether the current candidate fits the task and scene, supported by $e_t^{\mathrm{cand}}$. Thus, $r_t$ reviews execution from the previous round while evaluating the proposal for the current round. The outcome of $d_t$ becomes available only after execution, through $o_{t+1}$ and later reviews. This timing allows the history to retain delayed effects, such as an object slipping during transport.}

\subsection{Bounded Context Construction}
\label{sec:context_construction}

\wj{At each decision round, \method assembles a bounded multimodal context from the task instruction, robot action semantics, operating rules, and selected reference and online cycles. Tool definitions are supplied separately with the model request. Selected records retain their source and temporal associations, allowing the agent to connect an action with its execution feedback and subsequent observations.}

\wj{Context construction follows the information available during the control cycle. The proposal context $\mathcal{C}_t^{\mathrm{prop}}$ contains the task information, selected historical records, and current observation $o_t$. After preparing $a_t^c$ and generating $p_t$, the system forms
$\mathcal{C}_t^{\mathrm{review}}
    = \left(\mathcal{C}_t^{\mathrm{prop}}, a_t^c, p_t\right).$

The current review, decision, receipt, and next observation are not yet available at this stage. The agent therefore evaluates the candidate using prior execution evidence and its preview, without access to any information about the candidate's future outcome.}

\wj{The context is bounded by the agent's multimodal input budget at each step. Within this budget, the system prioritizes recent execution evidence and the current candidate while retaining selected reference and interaction records. This gives the review access to both immediate feedback and earlier experience without including the entire rollout in context. Section~\ref{sec:adapters} gives benchmark-specific observation and execution settings.}

\subsection{Geometric Preview, Review, and Execution}
\label{sec:preview_review_execution}

\wj{An embodiment-specific adapter visualizes the commanded motion through a geometric preview:
\begin{equation*}
    p_t = \operatorname{Preview}_{e}(o_t,a_t^c),
\end{equation*}
where $e$ denotes the robot embodiment and action interface. The adapter overlays the robot path and gripper events on the current image, as illustrated in Figure~\ref{fig:method}(a). It uses the candidate and robot geometry deterministically, without an additional agent call. The preview describes commanded robot motion; subsequent observations establish whether the intended grasp or object manipulation actually succeeds.}

\wj{The agent jointly produces the review and decision:
\begin{equation*}
    (r_t,d_t) = \operatorname{Agent}\!\left(\mathcal{C}_t^{\mathrm{review}}\right).
\end{equation*}
The review asks what the preceding execution accomplished and whether the current proposal is appropriate. Based on this evidence, $d_t$ selects an execution prefix, shortens the execution horizon, applies a bounded local correction, or temporarily invokes geometric control. Instructions require evidence of a preceding failure or a misaligned candidate when modifying a VLA proposal. The controller defines available actions and execution limits.}

\wj{The decision specifies the action branch, execution length, and any local translation, rotation, or gripper adjustment. In our experiments, corrections use 1--5 control steps, with translation and rotation bounded by 0.05\,m and 0.35\,rad. On LIBERO, the agent reviews the initial candidate of each execution window; VLA replanning every ten steps proceeds without high-level review.}

\wj{The controller carries out $d_t$ subject to the environment's native termination and success conditions, then returns $z_t$ and $o_{t+1}$. These complete the online cycle and become available for subsequent context construction. Review applies to the prepared candidate at the agent's decision point; backend replanning within an execution window follows the benchmark-specific protocol. Both models remain frozen throughout: the VLA receives current observations and the original task instruction $g$, while interaction context conditions the agent's execution decisions and corrections.}

\section{Experiments}
\label{sec:experiment}

Our experiments are based on EMERGE-Policy: \url{https://emerge-policy.github.io/EMERGE-Policy/}. \wj{Our experiments examine four questions. \textbf{RQ1:} How does \method compare with existing methods on RoboDojo and LIBERO? \textbf{RQ2:} How do proposal, preview, and pre-execution review contribute to task performance? \textbf{RQ3:} How does preview affect correction timing and control-step use? \textbf{RQ4:} How does the framework coordinate policy execution and local corrections on physical robots?}

\subsection{Experimental Setup}
\label{sec:adapters}

\paragraph{Benchmarks and metrics.}
\wj{We evaluate \method on ten RoboDojo tasks with five episodes per task (50 episodes) and on the Standard LIBERO suites over 2,000 episodes. We follow each benchmark's native success criteria. RoboDojo comparisons report mean task progress on a 0--100 scale, averaged equally across tasks; the ablations additionally report task success rates. LIBERO results report success rates for each suite and their mean. These metrics distinguish partial task progress from complete execution.}

\paragraph{Models and action interface.}
\wj{We use GPT6 Astra as the multimodal agent and $\pi_{0.5}$ as the VLA harness, with the corresponding pretrained \texttt{pi05\_libero} and \texttt{pi05\_robodojo} checkpoints. Both models remain frozen. The agent receives the original instruction, RGB observations, proprioception, and execution feedback, and selects actions through \texttt{execute\_robot\_action}. The VLA branch, \texttt{vla\_execute}, produces sequences of translation increments, rotation increments, and gripper commands from current observations and the original instruction. The agent does not replace this instruction with a generated subgoal. Geometric tools provide direct end-effector or gripper control through \texttt{move\_linear}, \texttt{move\_to\_pose}, and \texttt{set\_gripper}.}

\wj{Proposal and review use separate agent calls. A \texttt{prepare\_only} request returns a candidate without advancing the environment. Code computes its geometric preview without another agent call or simulation of object/contact outcomes. The agent then reviews the candidate together with preceding execution evidence and chooses its execution horizon or a corrective action. Selected prepared VLA candidates are reused rather than resampled after the agent completes its assessment of the prepared candidate.}

\paragraph{Benchmark-specific execution.}
\wj{On RoboDojo, the agent receives a head-camera image, two wrist-camera images, proprioception, and execution feedback. Preview images are resized to a maximum side length of 480 pixels. Standard VLA execution uses a 1--15-step prefix; geometric actions and VLA corrections use 1--5 steps. Local corrections are bounded by 0.05\,m in translation and 0.35\,rad in rotation. Native termination or applicable task-completion conditions can stop execution earlier.}

\wj{On LIBERO, the system uses external and wrist RGB images at $256\times256$ resolution, resized to $224\times224$ for the VLA. A VLA execution window lasts at most 100 native control steps. The executor first applies the reviewed prefix, then replans with $\pi_{0.5}$ every ten executed steps using updated observations. Only the initial candidate is reviewed by the high-level agent; internally replanned candidates are not reviewed individually. The window ends at its budget, cancellation, or native termination. Geometric actions and corrections retain the 1--5-step limit and the same translation/rotation bounds, implemented through the benchmark's native operational-space controller for end-effector motion.}







\subsection{Main Results on Benchmarks}
\label{sec:main_results}

\paragraph{RoboDojo comparison.}
\wj{Table~\ref{tab:robodojo_results} addresses \textbf{RQ1} on the ten-task RoboDojo evaluation. \method obtains the highest mean progress score among the listed methods, reaching 69.90 versus 62.60 for GPT-as-Policy Hybrid and 60.60 for one-shot RoboICL. It also completes 60\% of the 50 evaluated episodes. The task-level results reveal complementary strengths: \method reaches 100 progress on object classification, cloth folding, and bottle disposal, while other methods perform better on language-based classification, sequence sorting, number arrangement, packing, or tower building. Thus, the overall gain reflects stronger average performance, while task-level differences identify opportunities to improve action selection and execution.}

\wj{The variation across tasks also clarifies the intended role of the framework. A high-level agent can inspect a candidate and choose a local intervention, but successful execution still depends on the available policy and geometric tools. Strong progress on several tasks therefore coexists with incomplete execution on others. The following ablations examine the contributions of this interaction loop.}

\paragraph{LIBERO comparison.}
\wj{Table~\ref{tab:LIBERO-four-tasks} reports 98.3\% mean success for \method, compared with the listed $\pi_{0.5}$ baseline's 96.8\%. Gains are positive on all four suites and largest on Long (+3.2 percentage points), consistent with the value of execution review during extended tasks. \method obtains the highest listed scores on Goal and Spatial, while other systems lead on Object, Long, and overall mean success. The results show that context-guided review can complement a strong frozen VLA, while the benchmark comparison alone does not isolate how individual context components contribute to these gains.}

\wj{The suite-level pattern is informative because the baseline already approaches saturation on the shorter suites. Long leaves more room for improvement and requires maintaining task progress over an extended sequence of actions. Reviewing execution between policy windows offers opportunities to detect a deviation before it propagates into later stages. Isolating the benefit of earlier records requires a controlled comparison of context retention.}

\begin{table*}[t]
\caption{\wj{\textbf{RoboDojo comparison and component ablations.} Values are mean progress scores (0--100; higher is better) on ten tasks; Overall averages tasks equally. The \method column is the full G1/P1 configuration. G2 removes preview and independent review/decision; G3 replaces the proposal call with a default VLA candidate. P2 removes only the visual overlay; P3 removes derived geometric preview information. The full system has the highest overall progress, while the combined preview/review removal produces the largest reduction among these variants.}}
\label{tab:robodojo_results}

\centering
\begingroup
\footnotesize
\setlength{\tabcolsep}{2.2pt}
\renewcommand{\arraystretch}{1.18}
\setlength{\aboverulesep}{0pt}
\setlength{\belowrulesep}{0pt}

\newcolumntype{N}{>{\centering\arraybackslash}X}
\newcolumntype{G}{%
  >{\columncolor{hybridfill}[\tabcolsep][\dimexpr3\tabcolsep\relax]\centering\arraybackslash}X}
\newcolumntype{P}{%
  >{\columncolor{zeroshotfill}[\tabcolsep][\dimexpr3\tabcolsep\relax]\centering\arraybackslash}X}
\newcolumntype{O}{%
  >{\columncolor{oneshotfill}[\tabcolsep][0pt]%
    \centering\arraybackslash}p{.105\textwidth}}

\begin{tabularx}{\textwidth}{@{}
  >{\raggedright\arraybackslash}p{.19\textwidth}
  >{\centering\arraybackslash}p{26pt}
  N N
  N N
  >{\centering\arraybackslash}p{.075\textwidth}
  G G P P O
@{}}
\toprule

& & \multicolumn{2}{c}{}
  & \multicolumn{2}{c}{}
  & & \multicolumn{2}{>{\columncolor{hybridfill}}c}
      {\textbf{Decision-flow}}
  & \multicolumn{2}{>{\columncolor{zeroshotfill}}c}
      {\textbf{Preview}}
  & \\

& & \multicolumn{2}{c}{%
    \multirow{-2}{*}{%
      \shortstack{\textbf{GPT-as-Policy}\\\cite{su2026astra}}}}
  & \multicolumn{2}{c}{%
    \multirow{-2}{*}{%
      \shortstack{\textbf{RoboICL}\\\cite{liu2026roboicl}}}}
  & & \multicolumn{2}{>{\columncolor{hybridfill}}c}
      {\textbf{ablation}}
  & \multicolumn{2}{>{\columncolor{zeroshotfill}}c}
      {\textbf{ablation}}
  & \\

\multirow{-3}{*}{\textbf{Task}}
& \multirow{-3}{*}{\textbf{$\pi_{0.5}$}\,\cite{black2025pi05}}
& Direct & Hybrid & 0-shot & 1-shot
& \multirow{-3}{*}{%
    \shortstack{\textbf{Physical}\\\textbf{RSI}\,\cite{physicalrsi2026}}}
& G2 & G3 & P2 & P3
& \multirow{-3}{*}{\textbf{\method}} \\
\midrule

Organize the table
& 23.33 & 30.00 & 60.00 & 45.00 & 50.00 & 27.33
& 40.00 & 70.00 & 80.00 & 75.00 & 70.00 \\

Classify by language
& 0.60 & 60.00 & 38.00 & 44.00 & 44.00$^\dagger$ & 20.93
& 2.00 & 46.00 & 88.00 & 70.00 & 44.00 \\

Imitate sorting sequence
& 1.60 & 0.00 & 53.00 & 90.00 & 90.00 & 1.10
& 46.00 & 32.00 & 67.00 & 60.00 & 73.00 \\

Arrange largest number$^{*}$
& 2.29 & 57.00 & 50.00 & 71.00 & 58.00 & 21.03
& 14.00 & 52.00 & 50.00 & 52.00 & 51.00 \\

Pack objects into a box$^{*}$
& 18.36 & 50.00 & 50.00 & 16.00 & 36.00 & 19.55
& 32.00 & 42.00 & 17.00 & 45.00 & 35.00 \\

Classify objects
& 24.67 & 100.00 & 71.00 & 100.00 & 71.00 & 55.83
& 100.00 & 76.00 & 83.00 & 68.00 & 100.00 \\

Build Tower
& 37.73 & 12.00 & 64.00 & 16.00 & 100.00 & 37.13
& 46.00 & 82.00 & 100.00 & 82.00 & 66.00 \\

Make a Kong in Mahjong
& 26.67 & 0.00 & 40.00 & 0.00 & 0.00 & 82.00
& 40.00 & 80.00 & 60.00 & 60.00 & 60.00 \\

Fold clothes$^{*}$
& 29.12 & 40.00 & 100.00 & 4.00 & 84.00 & 45.60
& 100.00 & 84.00 & 52.00 & 84.00 & 100.00 \\

Put bottles in a bin
& 79.93 & 36.00 & 100.00 & 70.00 & 73.00 & 83.70
& 100.00 & 100.00 & 100.00 & 100.00 & 100.00 \\

\midrule
\textbf{Overall}
& 24.43 & 38.50 & 62.60 & 45.60 & 60.60 & 39.42
& 52.00 & 66.40 & 69.70 & 69.60 & \textbf{69.90} \\
\bottomrule
\end{tabularx}

\par\vspace{3pt}
\parbox{\textwidth}{\small\raggedright
$^{*}$ For tasks with random variants, Physical RSI uses
$0.4\,s_{\mathrm{standard}}+0.6\,s_{\mathrm{random}}$.
Overall is the unweighted mean over the ten tasks.
$\dagger$ denotes a reused zero-shot result in the one-shot column.
}
\endgroup
\end{table*}

\begin{table*}[t]
\caption{\wj{\textbf{Success rates on standard LIBERO suites.} Values are percentages; Average is the reported mean across suites. Bold marks the highest score in each column, including ties. Parentheses show gains over the displayed $\pi_{0.5}$ baseline in percentage points. \method improves over this baseline on all suites, with its largest gain on Long.}}
\label{tab:LIBERO-four-tasks}

\centering
\begingroup
\small
\setlength{\tabcolsep}{4pt}
\renewcommand{\arraystretch}{1.12}

\begin{tabular*}{0.8\textwidth}{@{}l@{\extracolsep{\fill}}ccccc@{}}
\toprule
\textbf{Method} & \textbf{Goal} & \textbf{Spatial}
& \textbf{Object} & \textbf{Long} & \textbf{Average} \\
\midrule

\multicolumn{6}{c}{%
  \textit{End-to-end policies and world-action models}} \\
\midrule

OpenVLA~\cite{openvla2024}
& 79.2 & 84.7 & 88.4 & 53.7 & 76.5 \\

$\pi_0$~\cite{black2024pi0}
& 95.8 & 96.8 & 98.8 & 85.2 & 94.2 \\

$\pi_{0.5}$~\cite{black2025pi05}
& 98.0 & 98.8 & 98.2 & 92.4 & 96.8 \\

AtomicVLA$^{*}$~\cite{zhang2026atomicvla}
& 97.2 & 98.8 & 98.8 & 96.2 & 97.8 \\

Cosmos Policy~\cite{kim2026cosmos}
& 98.2 & 98.1 & \textbf{100.0} & 97.6 & 98.5 \\

\midrule
\multicolumn{6}{c}{\textit{Harness-based RUAs}} \\
\midrule

Harness VLA (CC)
& 94.0 & 97.0 & \textbf{100.0} & 93.0 & 96.0 \\

RoboHarness~\cite{huang2026roboharness}
& -- & -- & -- & -- & 98.7 \\

EMERGE-Policy~\cite{fang2026emerge}
& 98.2 & 99.2 & \textbf{100.0}
& \textbf{97.8} & \textbf{98.8} \\

\midrule
\textbf{\method}
& \textbf{98.8}\,\textcolor{myred}{(+0.8)}
& \textbf{99.4}\,\textcolor{myred}{(+0.6)}
& 99.4\,\textcolor{myred}{(+1.2)}
& 95.6\,\textcolor{myred}{(+3.2)}
& 98.3\,\textcolor{myred}{(+1.5)} \\
\bottomrule
\end{tabular*}

\par\vspace{3pt}
\parbox{\textwidth}{\small\raggedright
AtomicVLA$^{*}$ is the $\pi_{0.5}$-based variant.
CC denotes Claude Code. ``--'' means a per-suite score
is not reported in the cited comparison.
}
\endgroup
\end{table*}

\begin{figure*}[t]
  \centering
  \includegraphics[width=0.8\textwidth]{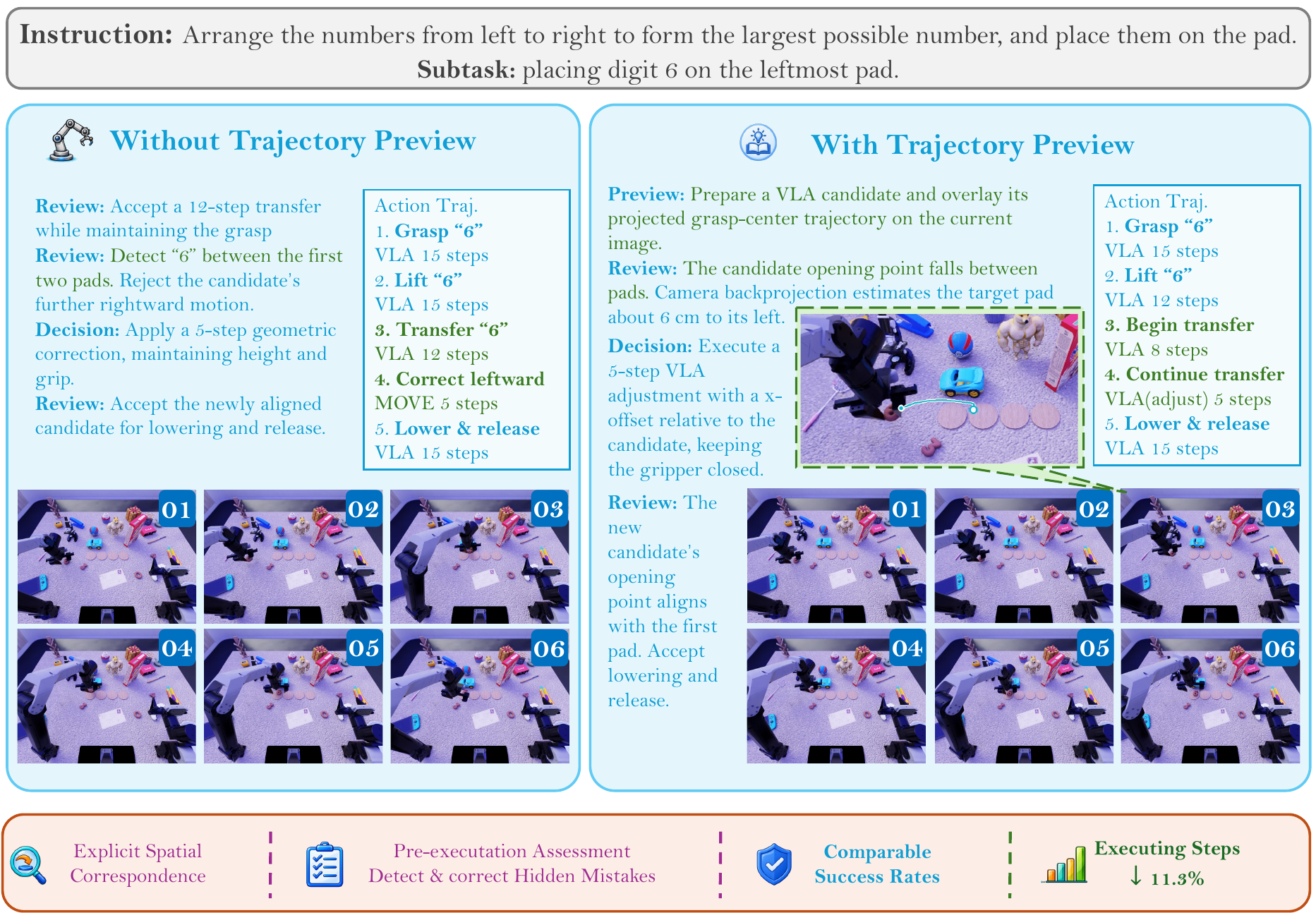}
  \caption{\wj{\textbf{Trajectory preview enables earlier correction in a number-arrangement example.} The traces compare execution without preview (left) and with preview (right) while placing digit 6 on the leftmost pad. Without preview, an observed transfer deviation prompts a geometric correction. With preview, the projected release location reveals the mismatch before lowering and release, prompting a local adjustment. The illustrated segments use 62 and 55 control steps, respectively (11.3\% fewer with preview).}}
  \label{fig:preview_comparison}
\end{figure*}

\begin{figure*}[t]
  \centering
  \includegraphics[width=\textwidth]{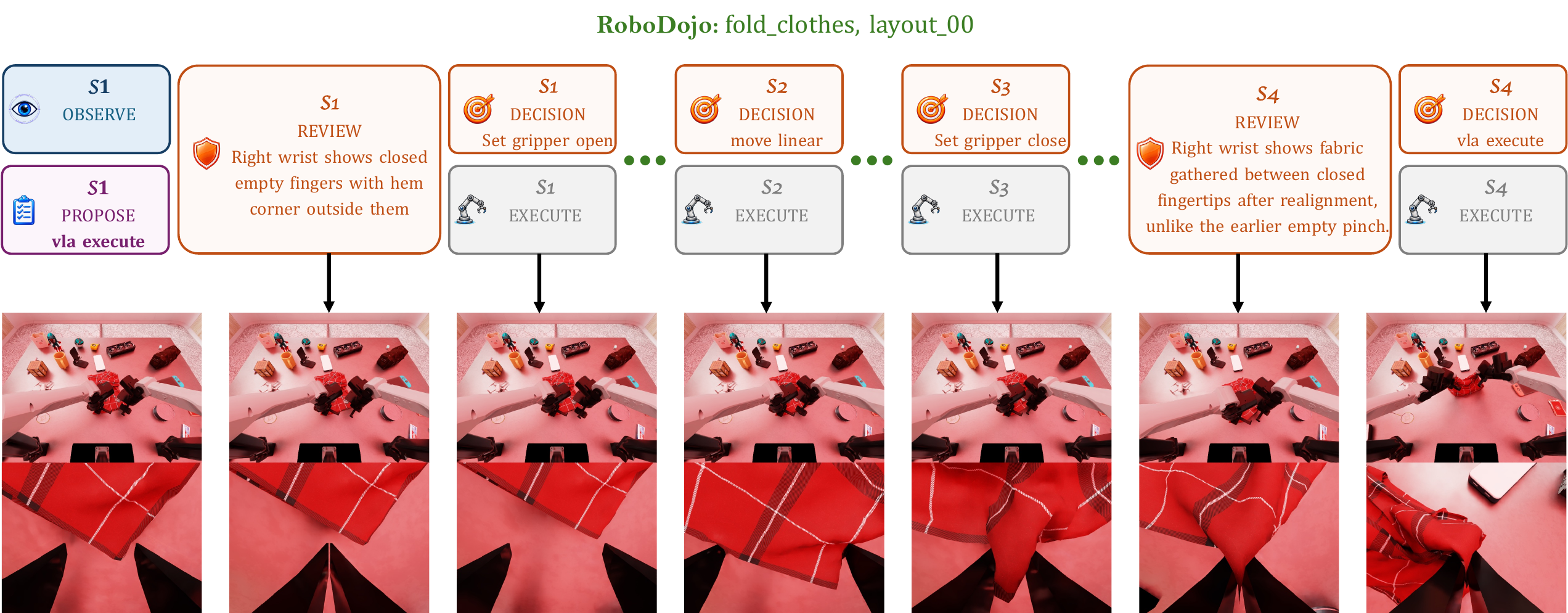}
\caption{\wj{\textbf{Execution evidence guides local grasp recovery during cloth folding.} In the \texttt{fold\_clothes} episode, wrist images show closed but empty fingers. The agent opens the gripper, repositions it, and closes it again. A review observes fabric between the fingers and resumes VLA execution. The trace links the failure, corrective decisions, commands, and verification of the recovered grasp.}}
  \label{fig:case_study}
\end{figure*}

\subsection{Mechanism Analysis and Case Studies}
\label{sec:component_analysis}
\subsubsection{Mechanism Analysis}
\wj{To address \textbf{RQ2}, we compare decision-flow and preview variants on the same ten RoboDojo tasks, using five fixed initial states per task (50 episodes per variant). Table~\ref{tab:robodojo_results} reports mean progress; the success rates below measure complete task execution. G1/P1 denotes the full configuration, with 60\% success and 69.9 mean progress.}

\paragraph{Proposal and pre-execution review.}
\wj{G2 removes both pre-execution preview and the independent review/decision call, directly executing a selected candidate with a fixed prefix. Success falls to 46\% and mean progress to 52.0. This comparison supports reviewing candidates before execution, although it measures the combined removal of preview and review. G3 retains both stages but replaces the explicit proposal call with a default VLA candidate. It reaches 52\% success and 66.4 mean progress. Its improvement over G2 and gap to the full system suggest complementary roles: review can intervene on an initial candidate, while the proposal call helps select an appropriate action modality and a concrete candidate for subsequent review.}

\paragraph{Visual overlay and geometric evidence.}
\wj{P2 removes the trajectory overlay but retains candidate actions and numerical geometric information. Success remains 60\%, and mean progress is nearly unchanged at 69.7, although individual tasks change in both directions. P3 additionally removes derived geometric preview information, leaving the original candidate action for review. Mean progress remains close at 69.6, but success falls to 52\%. These results distinguish the effects of geometry from its visual presentation: numerical geometric evidence retains the full configuration's aggregate success in this evaluation, while removing derived geometry reduces complete-task execution despite similar scores for partial progress through the evaluated tasks.}

\wj{The distinction between progress and success is particularly relevant here. An episode can complete several intermediate stages and still fail its final manipulation, yielding substantial progress without satisfying the task criterion. Thus, the similar progress scores of P1 and P3 do not imply equivalent execution reliability. At the same time, P2 shows that the visual overlay is not required to retain aggregate success in this evaluation. The evidence supports providing reviewable candidate geometry, with its most useful presentation depending on the task and available observations.}

\paragraph{Correction timing and execution steps.}
\wj{Figure~\ref{fig:preview_comparison} addresses \textbf{RQ3} through a number-arrangement example. Without trajectory preview, the agent detects a deviation after transfer and applies a geometric correction. With preview, it identifies the candidate's misaligned release location and adjusts the motion before lowering and release. The displayed action sequences contain 62 and 55 control steps, respectively, a reduction of 11.3\% in this illustrated segment. This example shows how earlier correction can reduce executed steps; it does not measure an overall wall-clock speedup or account for agent-inference latency.}

\paragraph{Reviewing physical outcomes.}
\wj{Figure~\ref{fig:case_study} illustrates recovery during cloth folding. Wrist observations show an empty grasp, prompting the agent to open the gripper, reposition, and close it again. A later review observes fabric between the fingers and resumes VLA execution. The trace connects failure evidence, a corrective decision, executed commands, and subsequent verification, illustrating how execution history informs the next action. These illustrative traces explain the loop's behavior without establishing recovery frequencies across the full evaluation.}

\wj{Together, the two cases separate prospective review from retrospective verification. Candidate geometry can reveal where a commanded motion will travel, allowing intervention before an unsuitable action is executed. Whether the robot actually grasps or manipulates an object, however, must be checked in later observations. Recording both stages in the interaction context keeps a proposed correction distinct from evidence that it worked. This distinction is central to using previous execution as guidance for the next decision while keeping the commanded motion distinct from what subsequent observations show about grasping and object manipulation in the environment.}

\subsubsection{Case Studies}

Table~\ref{tab:cloth-folding-review-case} gives the execution record for the cloth-folding recovery. The two cases below illustrate how trajectory preview and task history guide Review.

\paragraph{Trajectory preview reveals misalignment before execution.}
The robot must place the held object “6” upright on the leftmost pad. Preview overlays candidate waypoints on the scene so Review can compare the planned release point with the target pad while accounting~for~the~grasp~offset.

\begin{figure*}[t]
    \centering

    \begin{subfigure}[t]{0.235\textwidth}
        \centering
        \includegraphics[width=\linewidth]{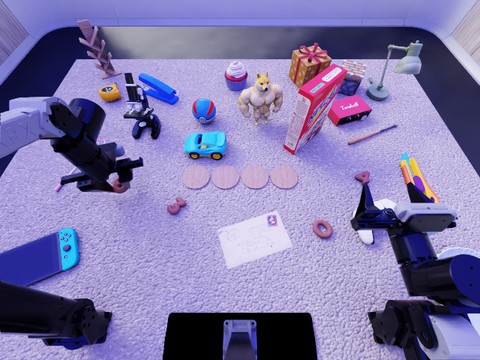}
        \caption{Without waypoint, step 60}
    \end{subfigure}
    \hfill
    \begin{subfigure}[t]{0.235\textwidth}
        \centering
        \includegraphics[width=\linewidth]{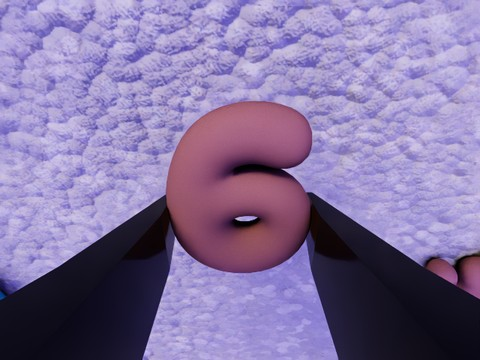}
        \caption{Without waypoint, step 60}
    \end{subfigure}
    \hfill
    \begin{subfigure}[t]{0.235\textwidth}
        \centering
        \includegraphics[width=\linewidth]{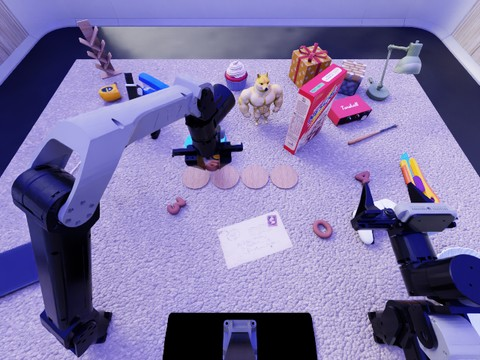}
        \caption{Without waypoint, step 72}
    \end{subfigure}
    \hfill
    \begin{subfigure}[t]{0.235\textwidth}
        \centering
        \includegraphics[width=\linewidth]{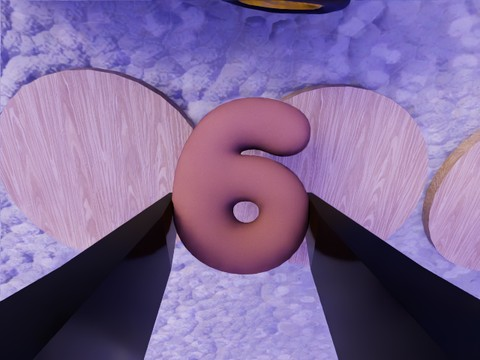}
        \caption{Without waypoint, step 72}
    \end{subfigure}

    \vspace{2pt}

    \begin{subfigure}[t]{0.235\textwidth}
        \centering
        \includegraphics[width=\linewidth]{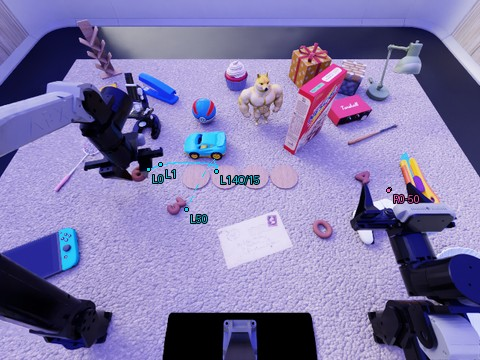}
        \caption{With waypoint, step 65}
    \end{subfigure}
    \hfill
    \begin{subfigure}[t]{0.235\textwidth}
        \centering
        \includegraphics[width=\linewidth]{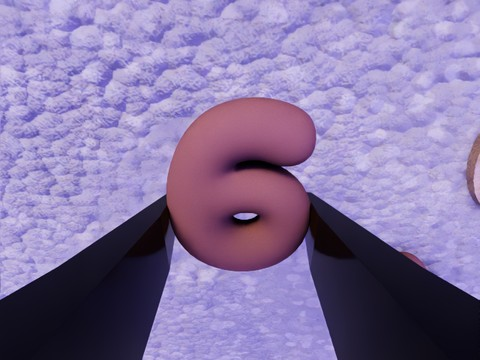}
        \caption{With waypoint, step 65}
    \end{subfigure}
    \hfill
    \begin{subfigure}[t]{0.235\textwidth}
        \centering
        \includegraphics[width=\linewidth]{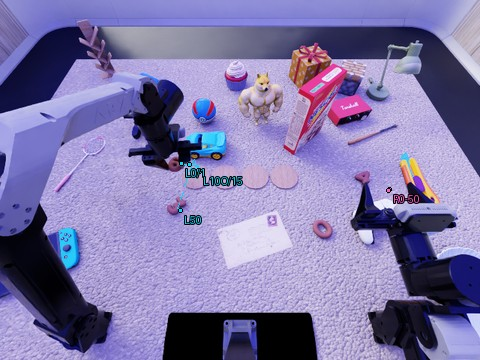}
        \caption{With waypoint, step 70}
    \end{subfigure}
    \hfill
    \begin{subfigure}[t]{0.235\textwidth}
        \centering
        \includegraphics[width=\linewidth]{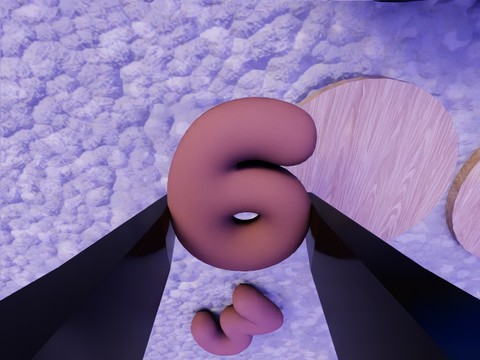}
        \caption{With waypoint, step 70}
    \end{subfigure}

    \caption{\textbf{Placement with and without trajectory preview.} (a)--(d) Without Preview, Review detects the lateral error after transfer. (e)--(h) With Preview, Review detects the offset before execution and checks the corrected alignment before release.}
    \label{fig:study_case_images}
\end{figure*}

Without Preview, Review accepts a 12-step transfer at step 60 because the candidate moves toward the pad row and keeps the gripper closed. At step 72, the observations show the object between the first two pads. The next candidate would move farther right before release, so Review requests a 40~mm leftward~correction (Figure~\ref{fig:study_case_images}(a)--(d)).

\begin{figure*}[!t]
    \centering
    \begin{subfigure}[t]{0.42\textwidth}
        \centering
        \includegraphics[width=\linewidth]{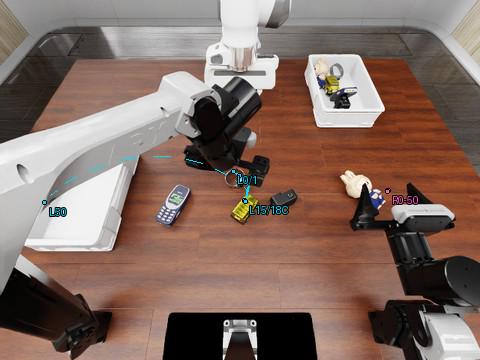}
        \caption{Step 515.}
        \label{fig:perception_gt_basket}
    \end{subfigure}\hfill
    \begin{subfigure}[t]{0.42\textwidth}
        \centering
        \includegraphics[width=\linewidth]{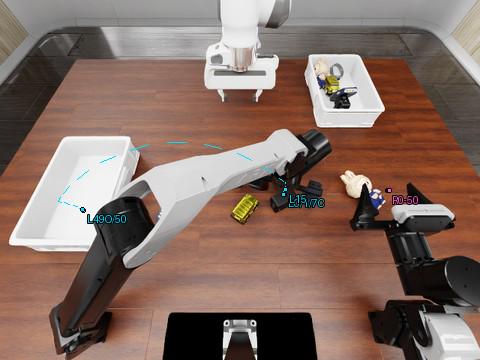}
        \caption{Step 535.}
        \label{fig:perception_sam3_basket_overlay}
    \end{subfigure}
    \caption{\textbf{Review corrects a grasp using task history.} The demonstrated order is black device, phone, watch, yellow vehicle, and plush toy. At step 515, the candidate would grasp the vehicle first. Four short corrections align the grasp with the black~device~at~step~535.}
    \label{fig:review}
\end{figure*}

\begin{table*}[!t]
\centering
\caption{\textbf{Cloth-folding recovery.} The table traces the missed right-hem grasp through realignment and a successful lift (Figure~\ref{fig:case_study}, Section~\ref{sec:component_analysis}). Each observation includes bimanual state, gripper state, joints, and images. The first column lists the control steps, review iteration, image directory, and candidate when available.}
\label{tab:cloth-folding-review-case}
\footnotesize
\setlength{\tabcolsep}{3pt}
\renewcommand{\arraystretch}{1.02}
\begin{tabular}{@{}
  >{\raggedright\arraybackslash}p{.147\textwidth}
  >{\raggedright\arraybackslash}p{.524\textwidth}
  >{\raggedright\arraybackslash}p{.300\textwidth}
@{}}
\toprule
\textbf{Execution record} & \textbf{Review} & \textbf{Decision} \\
\midrule
\textbf{241$\rightarrow$246}\newline Review 41\newline Images 0020\newline \texttt{vla\_execute}
&
\jsoncell{\{ "progress": \{ "done": [ "Both sleeves folded inward and retained after release" ], "current": "Verify both hem grips during initial lift", "todo": [ "Fold lower part upward", "Release folded garment", "Return both arms" ] \}, "last\_chunk": "progressing", "last\_chunk\_evidence": "Left cloth is gathered between closing fingers; right corner is within fingers but retention is still uncertain after the small lift.", "needed\_next": "Maintain closed grip targets and lift briefly to check both corners follow.", "vla\_next": "Raise both hem corners, but begin with right opening 0.188 before closing again.", "vla\_fit": "off\_track", "vla\_fit\_evidence": "Right opening increases from last requested 0.0016 to 0.188 during retention testing; this unnecessary relaxation conflicts with maintaining a secure grasp. Arm lift path is aligned." \}}
&
\jsoncell{\{ "action\_type": "vla\_execute", "parameters": \{ "step": 5, "adjust": \{ "left": \{ "gripper": "close" \}, "right": \{ "gripper": "close" \} \} \}, "reasoning": "Override only gripper commands to close while retaining original VLA arm joints for a brief retention test." \}}
\\
\midrule

\textbf{246$\rightarrow$251}\newline Review 43\newline Images 0021\newline \texttt{vla\_execute}
&
\jsoncell{\{ "progress": \{ "done": [ "Both sleeves folded inward and retained after release" ], "current": "Recover missed right hem grasp while preserving left grip", "todo": [ "Verify bilateral hem retention", "Fold lower part upward", "Release and return both arms" ] \}, "last\_chunk": "failed", "last\_chunk\_evidence": "Right wrist shows closed empty fingers with hem corner outside them; left fabric remains visibly pinched.", "needed\_next": "Open right hand for a realigned hem grasp while left holds.", "vla\_next": "Lift and carry both corners toward the upper torso with closed hands.", "vla\_fit": "off\_track", "vla\_fit\_evidence": "Bilateral folding depends on right retention, which visibly failed; no opening or retry precedes the carry." \}}
&
\jsoncell{\{ "action\_type": "set\_gripper", "parameters": \{ "steps": 5, "right": "open" \}, "reasoning": "Reopen the empty right hand at its current pose; keep the retained left corner stationary." \}}
\\
\midrule

\textbf{251$\rightarrow$256}\newline Review 45\newline Images 0022
&
\jsoncell{\{ "progress": \{ "done": [ "Both sleeves folded inward" ], "current": "Realign open right hand to missed hem corner", "todo": [ "Verify bilateral hem retention", "Fold lower part upward", "Release and return both arms" ] \}, "last\_chunk": "progressing", "last\_chunk\_evidence": "Right hand reopened without moving the retained left pinch; cloth corner remains ahead of the empty right fingers.", "needed\_next": "Approach forward, down and slightly inward to straddle the right hem." \}}
&
\jsoncell{\{ "action\_type": "move\_linear", "parameters": \{ "steps": 5, "right": \{ "delta\_m": [ -0.025, 0.025, -0.035 ], "gripper": "open" \} \}, "reasoning": "Prepared target projected outside the visible hem; add 2.5 cm inward shift for a bounded 4.97 cm approach while preserving left grip." \}}
\\
\midrule

\textbf{256$\rightarrow$261}\newline Review 47\newline Images 0023\newline \texttt{set\_gripper}
&
\jsoncell{\{ "progress": \{ "done": [ "Both sleeves folded inward" ], "current": "Secure realigned right hem grasp", "todo": [ "Verify bilateral hem retention", "Fold lower part upward", "Release and return both arms" ] \}, "last\_chunk": "progressing", "last\_chunk\_evidence": "Forward/down/inward correction brought hem visibly across the open right finger gap; left pinch remains intact.", "needed\_next": "Close right hand at the aligned hem position, then check retention on lift." \}}
&
\jsoncell{\{ "action\_type": "set\_gripper", "parameters": \{ "steps": 5, "right": "close" \}, "reasoning": "Close the aligned right fingers while holding both poses; contact image now differs from the earlier empty-grasp failure." \}}
\\
\midrule

\textbf{261$\rightarrow$268}\newline Review 49\newline Images 0024\newline \texttt{vla\_execute}
&
\jsoncell{\{ "progress": \{ "done": [ "Both sleeves folded inward and retained after release" ], "current": "Verify corrected bilateral hem grip on lift", "todo": [ "Fold lower part upward", "Release folded garment", "Return both arms" ] \}, "last\_chunk": "recovered", "last\_chunk\_evidence": "Right wrist shows fabric gathered between closed fingertips after realignment, unlike the earlier empty pinch; left fabric remains held.", "needed\_next": "Lift the hem briefly with both fingers closed and check retention.", "vla\_next": "Lifts both hem grips with zero opening for the first seven rows, then swings the lower section upward.", "vla\_fit": "on\_track", "vla\_fit\_evidence": "Initial lift preserves both closed targets and does not release before placement." \}}
&
\jsoncell{\{ "action\_type": "vla\_execute", "parameters": \{ "step": 7 \}, "reasoning": "Short closed-grip lift verifies the recovered right grasp before committing to forward folding." \}}
\\
\midrule

\textbf{268$\rightarrow$283}\newline Review 51\newline Images 0025\newline \texttt{vla\_execute}
&
\jsoncell{\{ "progress": \{ "done": [ "Sleeves folded inward", "Bilateral hem grip retained through initial lift" ], "current": "Fold lower section upward", "todo": [ "Release and verify folded shape", "Return both arms" ] \}, "last\_chunk": "progressing", "last\_chunk\_evidence": "Both wrist images retain fabric between fingertips after rising several centimetres; right recovery survived movement.", "needed\_next": "Carry the hem toward the upper garment while retaining both corners.", "vla\_next": "Both grasp centers advance toward the upper body as wrists rotate, with opening zero through row 15.", "vla\_fit": "on\_track", "vla\_fit\_evidence": "The coordinated path folds the lower section toward the torso and stops before any loosening." \}}
&
\jsoncell{\{ "action\_type": "vla\_execute", "parameters": \{ "step": 15 \}, "reasoning": "Execute the closed-grip folding sweep; stop before release to inspect cloth alignment." \}}
\\
\bottomrule
\end{tabular}
\end{table*}

With Preview, the overlay at step 65 places the proposed release about 6~cm to the right of the first-pad center. Review flags the candidate as \texttt{off\_track}, and the agent shifts the transfer 50~mm left while keeping its grasp. At step 70, the updated release point overlays the target pad and the wrist view confirms that the object remains held. Review then approves the descent and release, as~shown~in~Figure~\ref{fig:study_case_images}(e)--(h).

\begin{recordbox}{Review}
"progress": {
"done": ["Lifted 6"],
"current": "Position 6 above leftmost pad",
"todo": ["Release 6 upright on leftmost pad", "Place 4,3,0 on remaining pads", "Return arms"]
},
"last_chunk": "progressing",
"last_chunk_evidence": "6 moved upward with the left fingers and remains held in the wrist view.",
"needed_next": "Transfer 6 to the leftmost pad and check alignment before release.",
"vla_next": "Moves left arm inward to x -.079 y -.084 z .953 while holding gripper .33; opening begins later at row 17.",
"vla_fit": "on_track",
"vla_fit_evidence": "Closed transfer toward pad row with release excluded from the chosen prefix."
\end{recordbox}

\begin{recordbox}{Decision}
"action_type": "vla_execute",
"parameters": {"step": 12}
"reasoning": "Inspect destination alignment while 6 is still held above the pads."
\end{recordbox}

\begin{recordbox}{Review}
"progress": {
"done": ["Lifted 6"],
"current": "Center 6 above leftmost pad",
"todo": ["Release 6 upright", "Place 4,3,0", "Return arms"]
},
"last_chunk": "progressing",
"last_chunk_evidence": "6 remains held but is visually between pads one and two.",
"needed_next": "Shift 6 left over the first pad before lowering.",
"vla_next": "Moves farther right to x -.055 then lowers and opens.",
"vla_fit": "off_track",
"vla_fit_evidence": "First pad is to the left in both overhead and wrist views; the candidate increases the lateral placement error."
\end{recordbox}

\begin{recordbox}{Decision}
"action_type": "move_linear",
"parameters": {"steps": 5, "left": { "delta_m": [-0.04, 0, 0], "gripper": "keep" }}
"reasoning": "Shift held 6 40 mm left while preserving height and grip; inspect resulting centering."
\end{recordbox}

\begin{recordbox}{Review}
"progress": {
"done": [],
"current": "Align held 6 over first pad",
"todo": ["Lower and release 6", "Place 4 second", "Place 3 third", "Place 0 fourth", "Return arms"]
},
"last_chunk": "progressing",
"last_chunk_evidence": "6 stayed fixed between fingers through lift and sideways travel.",
"needed_next": "Carry toward first pad centered near x=-0.13,y=-0.085 while maintaining grip.",
"vla_next": "Transfers toward x=-0.068,y=-0.082 and then releases.",
"vla_fit": "off_track",
"vla_fit_evidence": "Overlay release is between pads; camera backprojection places first-pad center about 6 cm left of its release point."
\end{recordbox}

\begin{recordbox}{Decision}
"action_type": "vla_execute",
"parameters": {"step": 5, "adjust": { "left": { "delta_m": [-0.05, 0, 0], "delta_axis_angle": [0, 0, 0], "gripper": "close" } }},
"reasoning": "Shift the misaligned VLA transfer left; inspect actual motion before descending."
\end{recordbox}

\begin{recordbox}{Review}
"progress": {
"done": [],
"current": "Place 6 on first pad",
"todo": ["Verify release of 6", "Place 4 second", "Place 3 third", "Place 0 fourth", "Return arms"]
},
"last_chunk": "recovered",
"last_chunk_evidence": "Corrected transfer retained 6 and moved it toward first pad; no slip in wrist view.",
"needed_next": "Lower 6 onto first pad and release without moving sideways.",
"vla_next": "Aligns grasp center near -0.116,-0.085, descends to z=.786, and opens at row10.",
"vla_fit": "on_track",
"vla_fit_evidence": "Release now overlays first pad; 6 sits slightly left of grasp center, consistent with centering on pad."
\end{recordbox}

\begin{recordbox}{Decision}
"action_type": "vla_execute",
"parameters": {"step": 15},
"reasoning": "The corrected VLA destination fits the first pad, and opening occurs after descent."
\end{recordbox}


\paragraph{Task history guides grasp correction.}
In the sorting-sequence task, the interaction history identifies the black device as the first target. At step 515, the candidate's closure point projects onto the yellow vehicle. Review flags it as \texttt{off\_track}, and the agent switches to five-step geometric moves with the gripper open (Figure~\ref{fig:review}(a)).

The agent prepares and reviews new geometric candidates at steps 520, 525, and 530. At step 535, the device is between the fingers and the regenerated VLA candidate closes on the device center. Review approves a 15-step prefix for closure and an initial lift, with further transfer deferred until the grasp can be inspected (Figure~\ref{fig:review}(b)).

\begin{recordbox}{Review}
"progress": {
"done": ["Demo order: device, phone, watch, vehicle, plush"],
"current": "Device approach",
"todo": ["Device", "Phone", "Watch", "Vehicle", "Plush", "Return"]
},
"last_chunk": "progressing",
"last_chunk_evidence": "Open fingers advanced right; all foreground items remain on table.",
"needed_next": "Align above black device first",
"vla_next": "Descend and close over yellow vehicle",
"vla_fit": "off_track",
"vla_fit_evidence": "Close center at [0.013,-0.170,0.798] projects onto yellow vehicle, not black device at estimated x0.125."
\end{recordbox}

\begin{recordbox}{Decision}
"action_type": "move_linear",
"parameters": {"steps": 5, "left": { "delta_m": [0.045,0.005,-0.02], "gripper": "open" }},
"reasoning": "Reject wrong-order vehicle grasp; continue elevated device alignment."
\end{recordbox}

\noindent\textbf{Geometric corrections.} Each move takes five steps with the gripper open. The table gives xyz~offsets~in~metres.
\par\smallskip
{\footnotesize
\begin{tabular}{@{}l@{\qquad}l@{}}
\(515\to520\) & \([0.045, 0.005, -0.020]\) \\
\(520\to525\) & \([0.045, 0, -0.020]\) \\
\(525\to530\) & \([0.045, 0, -0.020]\) \\
\(530\to535\) & \([0, 0, -0.045]\)
\end{tabular}\par
}

\begin{figure*}[t]
  \centering
  \includegraphics[width=\textwidth]{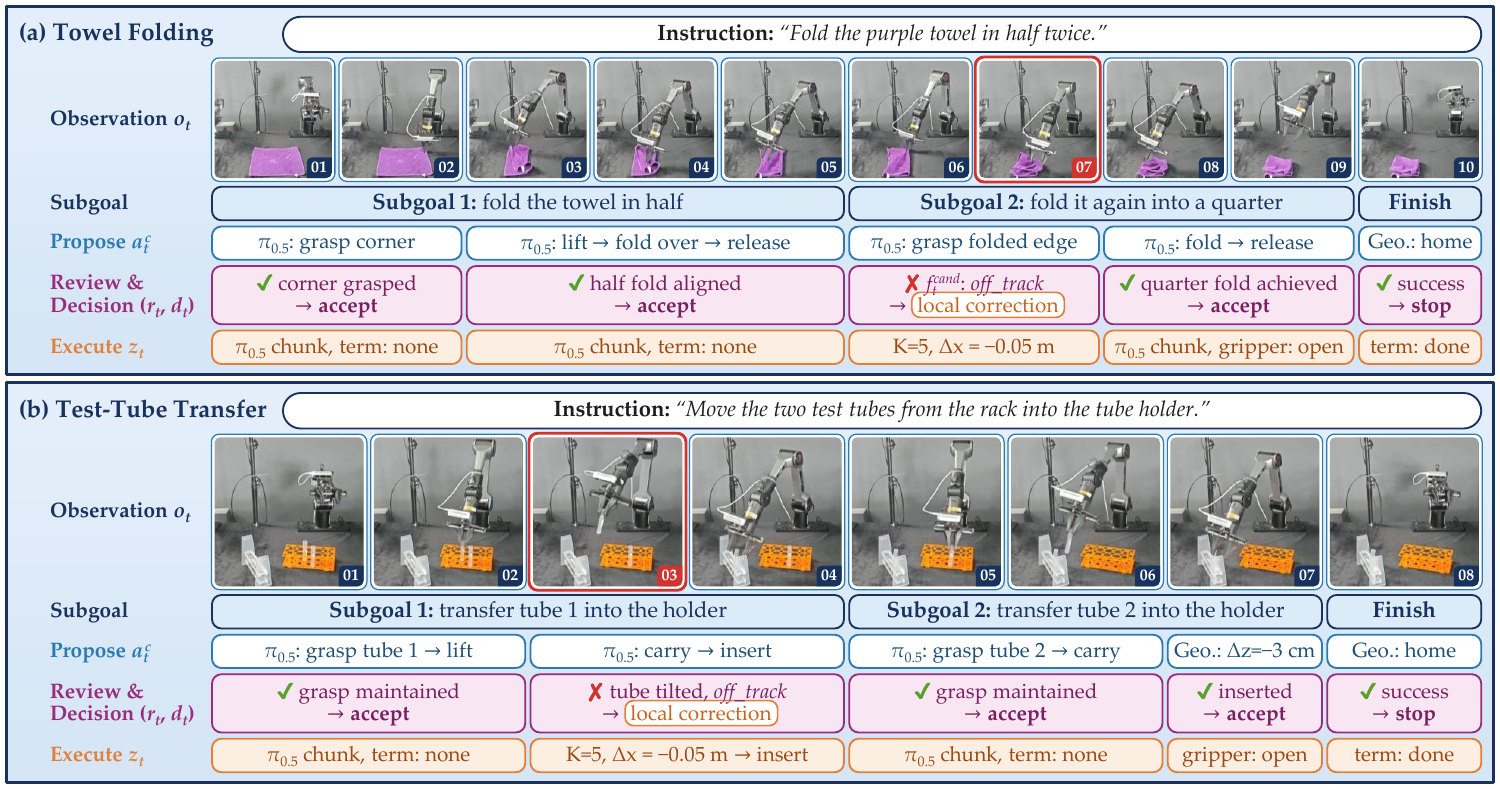}
\caption{\wj{\textbf{Context-guided action review on physical robots.} (a) Folding a towel twice. (b) Transferring two test tubes from a rack to a holder. Each rollout aligns observations and subgoals with candidate actions, review decisions, and executed commands. The interventions correct an off-track grasp or insertion before execution continues. Subsequent observations support verification and task completion.}}
  \label{fig:real_world}
\end{figure*}

\subsection{Real-World Experiments}
\label{sec:real_world_experiments}
\subsubsection{Experiment Settings and Preliminary Result}
\wj{To address \textbf{RQ4}, we demonstrate the framework on a physical manipulation platform. Figure~\ref{fig:real_world} presents towel-folding and test-tube transfer rollouts, aligning observations with subgoals, proposals, reviews, decisions, and executed commands. The traces show how the agent accepts suitable VLA actions and intervenes when a proposed motion conflicts with the current subgoal or observed execution state.}

\wj{In towel folding, the robot first folds a purple towel in half. Before grasping the folded edge for the second fold, review identifies an off-track candidate. The agent applies a five-step local correction with $\Delta x=-0.05\,\mathrm{m}$, then resumes VLA execution. A subsequent review recognizes the quarter fold and accepts release before completion. In test-tube transfer, the agent accepts a maintained grasp but detects a tilted tube during insertion. A local correction precedes insertion of the first tube; execution then proceeds to the second tube, with a geometric adjustment before release.
We evaluate each task over 100 real-world trials. \method achieves success
rates of \textbf{91\%} on the towel-folding task and \textbf{83\%} on the test-tube transfer
task, substantially outperforming the direct $\pi_{0.5}$ baseline, which
achieves 82\% and 78\%, respectively. These results demonstrate the effectiveness
of the proposed closed-loop interaction framework for real-world manipulation.
}

\wj{Both rollouts illustrate the intended use of context-guided review: retaining evidence of preceding execution, assessing the next candidate, and coordinating VLA and geometric actions to continue the task. They provide qualitative deployment examples; establishing broader real-world reliability requires repeated trials across a wider range of initial states, object configurations, and manipulation conditions encountered during physical deployment.}

\begin{figure*}[t]
  \centering
  \includegraphics[width=\textwidth]{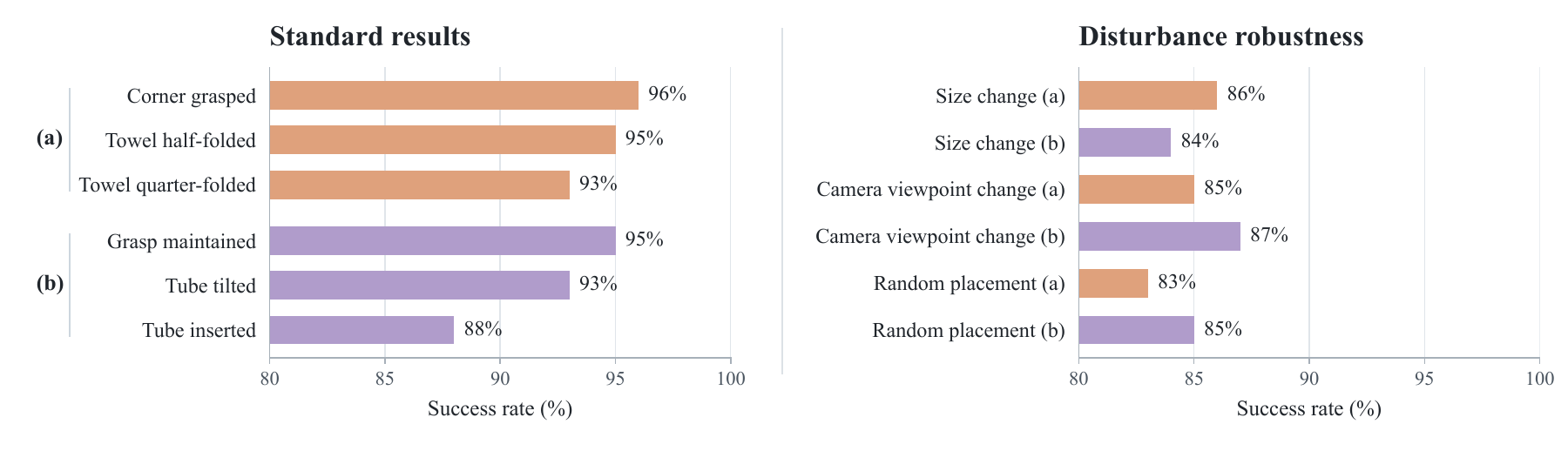}
\caption{\textbf{Real-robot experiment sub-task and robustness analysis.} Stage-wise task completion rates under nominal conditions ($100$ trials) and system robustness across object size variations, camera view reductions and random placement.}
  \label{fig:success_rates}
\end{figure*}

\subsubsection{Real-Robot Robustness}
\label{sec:Real-Robot Experiment Extension Research}

Each condition uses 100 trials. Figure~\ref{fig:success_rates}(a) breaks down the success rates in Section~\ref{sec:real_world_experiments} by stage. Figure~\ref{fig:success_rates}(b) reports how three perturbations affect Tasks A and B, shown~in~Figure~\ref{fig:real_world}.

\begin{itemize}[leftmargin=*,itemsep=1pt,topsep=2pt,parsep=0pt]
    \item \textbf{Object size.} Reducing the tube diameter and towel edge length by approximately 20\% lowers success by 5\% and 8\% on Tasks A and B, respectively.
    \item \textbf{Camera viewpoint.} Changing the camera view lowers success by 6\% on Task A and 5\% on Task B.
    \item \textbf{Initial placement.} Randomizing object positions lowers success by 8\% on Task A and 7\% on Task B.
\end{itemize}

\subsection{Execution Efficiency Study}
\label{sec:Execution Efficiency Study}

\begin{table*}[t]
\centering
\caption{\textbf{G1 task-level results.} Bold tasks also appear in Table~\ref{tab:method-comparison}.}
\label{tab:g1-detailed-results}
\small
\renewcommand{\arraystretch}{1.09}
\setlength{\tabcolsep}{4pt}
\begin{tabular*}{\textwidth}{@{\extracolsep{\fill}}lrrrrrr@{}}
\toprule
Task
& \makecell[r]{Success rate\\(success/valid)}
& Score
& \makecell[r]{Tokens\\(M)}
& Model calls
& \makecell[r]{LLM time\\(min)}
& \makecell[r]{Episode time\\(min)} \\
\midrule
\texttt{organize\_table} & 20\% (1/5) & 70 & 4.349 & 232.4 & 43.32 & 52.04 \\
\texttt{classify\_objects\_by\_language} & 40\% (2/5) & 44 & 4.889 & 270.6 & 49.86 & 59.96 \\
\texttt{imitate\_sorting\_sequence} & 60\% (3/5) & 73 & 5.786 & 309.8 & 57.54 & 71.2 \\
\texttt{arrange\_largest\_number} & 40\% (2/5) & 51 & 4.921 & 269.8 & 50.6 & 61.06 \\
\texttt{pack\_objects\_into\_box} & 20\% (1/5) & 35 & 6.688 & 360.6 & 70.15 & 82.97 \\
\textbf{\texttt{classify\_objects}} & \textbf{100\% (5/5)} & \textbf{100} & \textbf{3.604} & \textbf{196.4} & \textbf{36.39} & \textbf{45.17} \\
\textbf{\texttt{build\_tower}} & \textbf{60\% (3/5)} & \textbf{66} & \textbf{3.09} & \textbf{165.8} & \textbf{33.44} & \textbf{41.58} \\
\texttt{make\_kong} & 60\% (3/5) & 60 & 2.266 & 119.8 & 23.79 & 29.2 \\
\texttt{fold\_clothes} & 100\% (5/5) & 100 & 1.13 & 62.2 & 10.22 & 14.75 \\
\textbf{\texttt{put\_bottles\_into\_dustbin}} & \textbf{100\% (5/5)} & \textbf{100} & \textbf{1.964} & \textbf{105.6} & \textbf{20.06} & \textbf{25.05} \\
\midrule
\textbf{Overall} & \textbf{60\% (30/50)} & \textbf{69.9} & \textbf{3.869} & \textbf{209.3} & \textbf{39.54} & \textbf{48.3} \\
\bottomrule
\end{tabular*}
\end{table*}

\begin{table*}[t]
\centering
\caption{\textbf{G2 task-level results.} Bold tasks also appear in Table~\ref{tab:method-comparison}.}
\label{tab:g2-detailed-results}
\small
\renewcommand{\arraystretch}{1.09}
\setlength{\tabcolsep}{4pt}
\begin{tabular*}{\textwidth}{@{\extracolsep{\fill}}lrrrrrr@{}}
\toprule
Task
& \makecell[r]{Success rate\\(success/valid)}
& Score
& \makecell[r]{Tokens\\(M)}
& Model calls
& \makecell[r]{LLM time\\(min)}
& \makecell[r]{Episode time\\(min)} \\
\midrule
\texttt{organize\_table} & 20\% (1/5) & 40 & 2.304 & 137.4 & 64.29 & 76.16 \\
\texttt{classify\_objects\_by\_language} & 0\% (0/5) & 2 & 2.911 & 166.8 & 82.63 & 94.37 \\
\texttt{imitate\_sorting\_sequence} & 40\% (2/5) & 46 & 3.673 & 215.6 & 103.69 & 120.9 \\
\texttt{arrange\_largest\_number} & 0\% (0/5) & 14 & 3.153 & 183.4 & 80.89 & 94.75 \\
\texttt{pack\_objects\_into\_box} & 20\% (1/5) & 32 & 2.574 & 153.4 & 78.34 & 89.23 \\
\textbf{\texttt{classify\_objects}} & \textbf{100\% (5/5)} & \textbf{100} & \textbf{1.331} & \textbf{81.6} & \textbf{43.17} & \textbf{50.45} \\
\textbf{\texttt{build\_tower}} & \textbf{40\% (2/5)} & \textbf{46} & \textbf{2.351} & \textbf{144.8} & \textbf{73.35} & \textbf{81.78} \\
\texttt{make\_kong} & 40\% (2/5) & 40 & 1.405 & 89.2 & 52.57 & 58.7 \\
\texttt{fold\_clothes} & 100\% (5/5) & 100 & 0.398 & 29 & 13.78 & 18.15 \\
\textbf{\texttt{put\_bottles\_into\_dustbin}} & \textbf{100\% (5/5)} & \textbf{100} & \textbf{0.561} & \textbf{36.2} & \textbf{13.33} & \textbf{17.54} \\
\midrule
\textbf{Overall} & \textbf{46\% (23/50)} & \textbf{52} & \textbf{2.066} & \textbf{123.7} & \textbf{60.6} & \textbf{70.2} \\
\bottomrule
\end{tabular*}
\end{table*}

Tables~\ref{tab:g1-detailed-results} and~\ref{tab:g2-detailed-results} compare G1 and G2 on ten tasks with five valid episodes per task. G1 achieves 60\% success (30/50) and a mean score of 69.9, versus 46\% (23/50) and 52.0 for G2. G1 matches or exceeds G2's success rate on every task and scores higher on seven. The largest score gaps occur in language-based object classification (44 vs.\ 2), largest-number arrangement (51 vs.\ 14), and sorting-sequence imitation~(73~vs.~46).

G2 uses 2.066M tokens and 123.7 calls per episode, versus 3.869M and 209.3 for G1, reducing token use by 46.6\% and calls by 40.9\%. G2 takes 60.6 minutes of LLM time and 70.2 minutes per episode, versus 39.54 and 48.3 for G1, increases of 53.3\% and 45.3\%, respectively. G1 has shorter LLM and episode times on all ten tasks. G2 saves tokens and model calls, while G1~reduces~measured~runtime.

Table~\ref{tab:method-comparison} compares G3 and RoboICL on three tasks. With zero- and one-shot prompting, RoboICL averages progress scores of 62.0 and 81.3 at 3.639M and 4.643M tokens per episode, respectively. G3 scores 76.3 and succeeds in 11 of 15 valid episodes (73.3\%). It uses 2.541M tokens per episode, 30.2\% fewer than zero-shot RoboICL and 45.3\% fewer than one-shot RoboICL.

G3 scores 80 on Build Tower (RoboICL: 16/100), 49 on Classify Objects (100/71), and 100 on Put Bottles into Dustbin (70/73), with RoboICL scores ordered zero-shot then one-shot. G3 completes all five episodes of the last task. RoboICL success rates are unavailable.

Across ten tasks, Hybrid averages 12.50M tokens per episode versus 22.65M for Direct, a 44.8\% reduction. In the paired Build Tower example, Hybrid uses 14.050M tokens and Direct uses 28.536M.

\begin{table*}[t]
\centering
\caption{\textbf{Performance and efficiency across methods.} Task-level results and aggregate performance, token use, and runtime.}
\label{tab:method-comparison}
\small
\setlength{\tabcolsep}{5pt}
\renewcommand{\arraystretch}{1.12}
\resizebox{\textwidth}{!}{%
\begin{tabular}{llcrrrr}
\toprule
Task
& Method / Setting
& \makecell{Success Rate\\(Success/Valid)}
& \makecell{Progress\\Score}
& \makecell{Total Tokens\\(M)}
& \makecell{API / LLM\\Time (min)}
& \makecell{Wall / Episode\\Time (min)} \\
\midrule

\textbf{Build Tower}
& RoboICL, shot 0 & -- & 16  & 5.040    & 48.8  & 58.7  \\
& RoboICL, shot 1 & -- & 100 & 3.265    & 31.5  & 37.9  \\
& G3                & 80.0\% (4/5) & 80 & 2.709 & 47.13 & 55.93 \\
& GPT-6 Astra (Direct) & -- & -- & 28.536185\textsuperscript{a} & -- & -- \\
& $\pi_{0.5}$ + GPT-6 Astra (Hybrid) & -- & -- & 14.050329\textsuperscript{a} & -- & -- \\
\addlinespace

\textbf{Classify Objects}
& RoboICL, shot 0 & -- & 100 & 2.632 & 29.9  & 37.4  \\
& RoboICL, shot 1 & -- & 71  & 5.573 & 43.3  & 52.8  \\
& G3                & 40.0\% (2/5) & 49 & 3.188 & 35.01 & 58.01 \\
\addlinespace

\textbf{Put Bottles into Dustbin}
& RoboICL, shot 0 & -- & 70 & 3.246 & 31.4 & 37.9 \\
& RoboICL, shot 1 & -- & 73 & 5.091 & 38.8 & 46.3 \\
& G3                & 100.0\% (5/5) & 100 & 1.728 & 39.04 & 44.71 \\

\midrule
\textbf{Overall (3 tasks)}
& RoboICL, shot 0 & -- & 62.0 & 3.639 & 36.70 & 44.67 \\
& RoboICL, shot 1 & -- & 81.3 & 4.643 & 37.87 & 45.67 \\
& G3 & 73.3\% (11/15) & 76.3 & 2.541 & 40.39 & 52.88 \\

\textbf{Overall (10 tasks)}
& GPT-6 Astra (Direct) & -- & -- & 22.65 & -- & -- \\
& $\pi_{0.5}$ + GPT-6 Astra (Hybrid) & -- & -- & 12.50 & -- & -- \\

\bottomrule
\end{tabular}%
}

\vspace{3pt}
\begin{minipage}{\textwidth}
\footnotesize
\textit{Notes.} Calls are omitted. RoboICL success rates were not reported. RoboICL overall scores, token counts, API times, and wall times are unweighted means over the three listed tasks. G3 overall results are reported over the same three tasks. Direct and Hybrid overall token counts are mean tokens per episode over ten tasks. The Build Tower token values marked with \textsuperscript{a} are paired-example counts. This is the only task with a Direct--Hybrid comparison at the episode level. RoboICL time values are API and wall times; G3 values are LLM and episode times.
\end{minipage}
\end{table*}

\section{Conclusion}
\label{sec:conclusion}



\wj{We present \method, a framework that connects interaction experience with execution of frozen robot policies. A context links proposed actions, agent decisions, controller feedback, and observed outcomes, while geometric previews make motions accessible to review. These components allow a frozen multimodal agent to select execution horizons, apply local corrections, and retain evidence for decisions. Results on RoboDojo and LIBERO show improved performance over the VLA baseline, and ablations and execution traces clarify how proposal, preview, and review contribute to task completion and corrective behavior.}

\wj{Our evaluation covers limited tasks and embodiments, with qualitative real-world evidence from illustrative rollouts. Geometric previews show commanded motion but leave contact outcomes to visual verification. Future work can explore selective experience retrieval and uncertainty-aware review to improve reliability and efficiency, supported by real-world evaluation.}

\newpage


\clearpage
\bibliographystyle{unsrt}
\bibliography{ref}
\end{document}